\PassOptionsToPackage{table}{xcolor}
\documentclass[letterpaper]{gtech}
\usepackage{amsmath,amssymb}
\usepackage{tabularx,array,enumitem}
\definecolor{TitleTint}{HTML}{E6F6FF}
\hypersetup{pdftitle={Human-Venus - A Vision-Language Model for Human-Centric Image and Video Understanding},
 pdfsubject={English manuscript and evaluation results},bookmarksdepth=3,bookmarksnumbered=true}
\DeclareCaptionFont{figuretext}{\nonfrenchspacing}
\makeatletter
\AtBeginDocument{%
  \NAT@longnamesfalse
  \def\NAT@sort{\@ne}%
  \setcitestyle{authoryear,round,semicolon,aysep={,},yysep={,}}%
  \let\cite\citep
  \let\citet\citep
  
}
\makeatother

\counterwithin{table}{section}
\counterwithin{figure}{section}
\counterwithin{equation}{section}

\renewcommand{\thefigure}{\thesection-\arabic{figure}}

\renewcommand{\arraystretch}{1.17}
\newcolumntype{P}[1]{>{\raggedright\arraybackslash}p{#1}}
\newcolumntype{Y}{>{\raggedright\arraybackslash}X}

\newcommand{\ReportTableFont}{\fontsize{9}{11}\selectfont}
\DeclareCaptionFont{reporttable}{\ReportTableFont}
\newcommand{\ReportTableSetup}[2]{%
  \ReportTableFont
  \setlength{\tabcolsep}{#1}%
  \renewcommand{\arraystretch}{#2}}
\title{\textcolor[HTML]{0369FF}{Human-Venus}: A Vision-Language Model for\\Human-Centric Image and Video Understanding}
\author{Xiaoyang Yi, Wei Zhang, Qi Guo, Xiang Zeng, Tong Niu, Yuge Huang\textsuperscript{*}, Jian Liu\textsuperscript{*}, Weiqiang Wang}
\hypersetup{pdfauthor={Xiaoyang Yi, Wei Zhang, Qi Guo, Xiang Zeng, Tong Niu, Yuge Huang, Jian Liu, Weiqiang Wang}}
\newcommand{\ProjectURL}{https://github.com/ant-research/Human-Venus}
\newcommand{\MSModelURL}{https://www.modelscope.cn/models/AntResearch/Human-Venus}
\newcommand{\ModelURL}{https://huggingface.co/AntResearch/Human-Venus}
\date{December 2026}
\abstract{\begingroup\parfillskip=0pt plus .27\linewidth\relax Human understanding ranges from reading subtle changes in expression and posture to interpreting behavior in complex social settings. Multimodal large language models can describe an event in considerable detail yet struggle to give a coherent account of each participant's actions. We address this gap with \textbf{\mbox{Identity-Aware} Human Understanding}, a framework that takes the individual as its unit of analysis and relates a person's enduring identity to their changing appearance and behavior. Its five interrelated dimensions capture a person's appearance and state at each moment, trace the course of their actions, and describe how they interact with other people and their surroundings. These observations help explain a person's intentions in context. Building on this framework, we develop \textbf{\mbox{Human-Venus}}, a human-centric multimodal large language model for fine-grained understanding of individuals in images and videos. We link annotations from diverse sources into person-specific evidence chains, yielding over 620,000 training examples at multiple levels of detail. During multitask supervised fine-tuning, shared low-rank adaptation and multimodally conditioned sparse expert routing enable joint learning across all five dimensions. To evaluate these capabilities, we introduce \textbf{Individua}, a multimodal benchmark with 5,000 questions across 18 subtasks. The questions and reference answers link each person's actions and role in an event to their intentions and circumstances. In comparisons with 14 open-source models and three leading closed-source models, \mbox{GPT-5.6-Sol}, \mbox{Gemini-3.7-Flash}, and \mbox{Qwen3.8-Max}, \mbox{Human-Venus} ranks first overall on Individua and on seven of eight public human-centric benchmarks. These results establish its leading performance across human-centric tasks. \mbox{Human-Venus} also outperforms its base model on all three general video benchmarks, demonstrating strong cross-task generalization.
\par\endgroup}

\ifPDFTeX
\else
  \AtBeginDocument{}
\fi
\newcommand{\headingroom}{\roomforheading{4}}
\newcommand{\roomforheading}[1]{%
  \par\penalty0\relax
  \ifdim\dimexpr\pagegoal-\pagetotal\relax>0pt
    \ifdim\dimexpr\pagegoal-\pagetotal\relax<#1\baselineskip\pagebreak[4]\fi
  \fi}
\DeclareMathSizes{9.45}{9}{7}{5}
\DeclareMathSizes{10.7}{10.7}{7}{5}
\begin{document}
\normalsize
\maketitle
\begingroup
\renewcommand{\thefigure}{1}
\par\vspace{17pt}
\noindent\makebox[\linewidth][c]{\includegraphics[width=.83\linewidth]{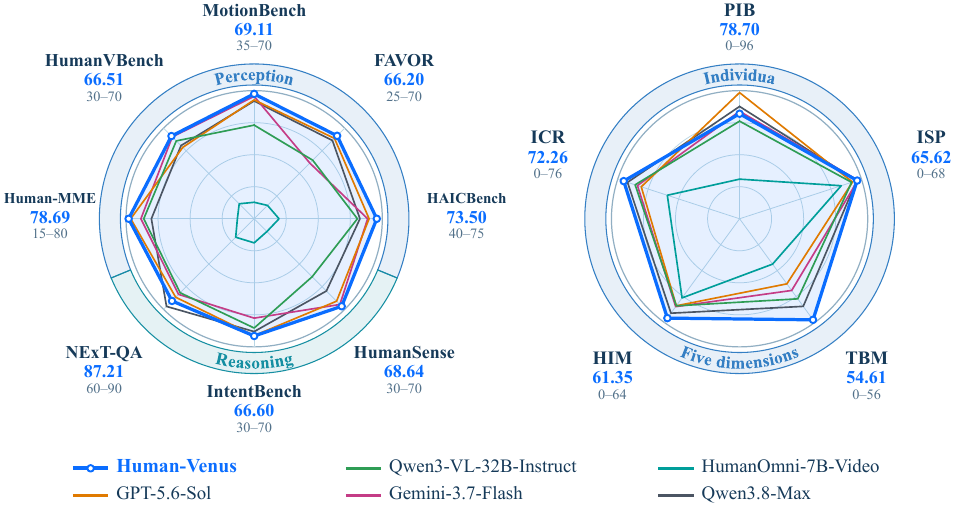}}\par
\captionsetup{skip=10pt,hypcap=false}
\captionof{figure}{Human-centric benchmarks on the left and Individua on the right. Table~\ref{tab:framework} defines the five dimensions of Individua, and the gray labels show the range of each axis.}
\endgroup
\par\vfill
{\footnotesize\hrule width .22\linewidth height .35pt\nobreak
\noindent\textsuperscript{*}Corresponding authors: Jian Liu and Yuge Huang (\{rex.lj, huangyuge.hyg\}@antgroup.com).\par}
\clearpage

\begingroup
\normalsize
\headingroom
\section{Introduction}
\label{sec:introduction}

Understanding people in visual scenes requires accounting for both the continuity of a person's identity and the constant changes in their state and behavior. This problem connects visual perception with higher-level reasoning. People have distinctive physical features, perform actions, and take part in social interactions~\cite{hcfmsurvey,chenhumanintelligence}. Changes in pose and viewpoint can make it difficult to match the same person across observations~\cite{reid,reidsurvey}. Yet those very changes can reveal how an action unfolds. Even within a shared activity, participants may have different experiences, play different roles, and pursue different goals~\cite{socialaisurvey}. As multimodal large language models learn to interpret increasingly complex scenes, a central goal of human-centric research is to bring these observations together into a coherent account of how each individual appears, acts, and relates to others.

Research on human-centric multimodal models now extends from detailed visual perception to the interpretation of complex behavior in social settings. HumanVLM~\cite{humanvlm} and \mbox{HumanOmni}~\cite{humanomni} use large-scale human-centric data and specialized representations to capture fine visual details. HumanOmniV2~\cite{humanomniv2} draws on the wider scene to infer intentions and emotions. Other work links observations of a particular person. VideoForest~\cite{videoforest} follows individuals across videos through their trajectories, while \mbox{ISYV-Model}~\cite{isyv} uses a reference image to guide reasoning about a person's actions and their timing. A gap remains between understanding an event and understanding each participant. As Figure~\mbox{\ref{fig:comparison}(a)} illustrates, a model can recognize actions and their order yet confuse the initiator of an action with its recipient. Recent work also finds that changing only the person a question refers to often leaves a video model's answer unchanged~\cite{charactertrack}.

\begin{figure}[!htbp]
\centering
\includegraphics[width=.967\linewidth]{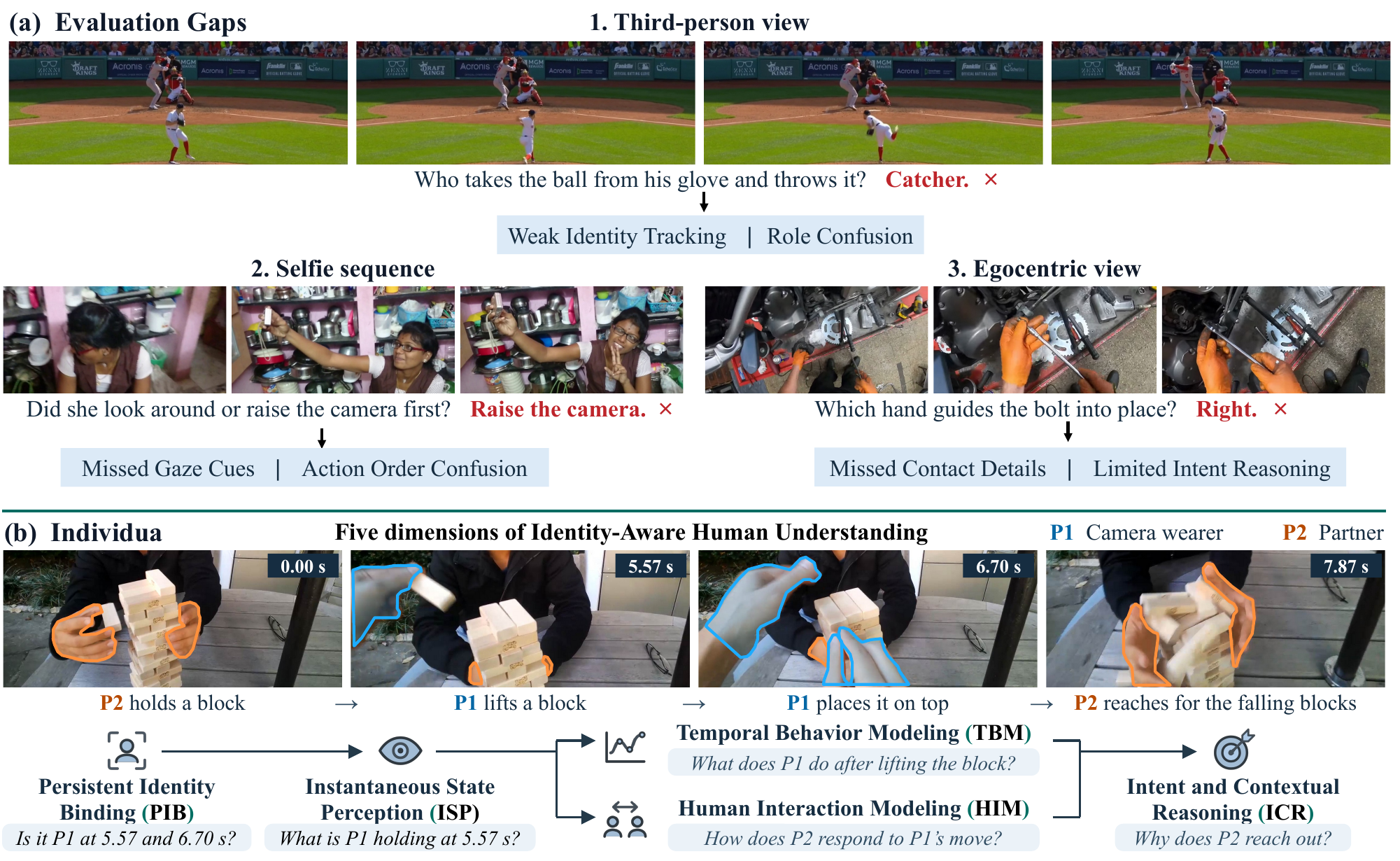}
\caption{Human understanding at the individual level. (a) A red $\times$ marks a wrong answer. Labels identify gaps in existing evaluations. (b) Individua examines a shared activity across the five dimensions of Identity-Aware Human Understanding.}

\label{fig:comparison}
\end{figure}

When a question shifts from one participant to another, the relevant actions, roles, and intentions can change even though the scene remains the same. Identity thus provides a common reference for connecting observations of a person. We build on this insight to propose Identity-Aware Human Understanding. As Figure~\ref{fig:comparison}(b) illustrates, Persistent Identity Binding (PIB) and Instantaneous State Perception (ISP) allow a model to follow the same person across observations while preserving the details of each moment. As observations accumulate, two complementary perspectives emerge. Temporal Behavior Modeling (TBM) traces how an action unfolds through successive changes in the person's state. Human Interaction Modeling (HIM) relates that action to others and the environment to establish the person's role in a shared activity. Intent and Contextual Reasoning (ICR) draws on both perspectives to explain why the person acts, what conditions make the action possible, and how it affects the course of events.

Existing approaches to human understanding often specialize in particular tasks and forms of supervision~\cite{chenhumanintelligence}. A model that describes an activity in detail may struggle to distinguish the participants across views, while methods that follow a particular person often rely on a predefined reference and a fixed question format. To bring these capabilities together across images and videos, we develop \mbox{Human-Venus}, a human-centric multimodal large language model. We link identity annotations, local visual details, and action sequences into person-specific evidence chains to construct over 620,000 training examples. During multitask supervised fine-tuning of \mbox{Qwen3.5-27B}~\cite{qwen35}, shared low-rank adapters learn representations of people across all five dimensions. Because the relevant evidence can shift within an answer, sparse routers select experts for each token according to its visual and linguistic context.

To evaluate these capabilities, we introduce Individua, a benchmark for Identity-Aware Human Understanding. Its 18 subtasks comprise 5,000 questions, each independently reviewed by at least two models. Reference images, spatial markers, and behavioral descriptions identify the target person. Tasks range from matching people across views and time to interpreting their roles and intentions in complex interactions. On Individua and 11 public benchmarks, we compare \mbox{Human-Venus} with 14 open-source models and three leading closed-source models, \mbox{GPT-5.6-Sol}, \mbox{Gemini-3.7-Flash}, and \mbox{Qwen3.8-Max}. \mbox{Human-Venus} ranks first overall on Individua and leads in TBM, HIM, and ICR, surpassing the strongest closed-source model in TBM by 7.28 points. It ranks first on seven of eight public human-centric benchmarks spanning fine-grained perception, behavior analysis, and contextual reasoning. \mbox{Human-Venus} also outperforms its base model on all three general video \mbox{benchmarks}, demonstrating strong cross-task generalization beyond human-centric tasks.

\par\noindent\textit{Contributions}\par
\begin{itemize}[leftmargin=1.35em,itemsep=3pt,topsep=3pt,parsep=0pt]
\item \textbf{Identity-Aware Human Understanding.} We propose a framework that takes the individual as its unit of analysis. Its five dimensions relate observations of the same person to changes in their state, the course of their actions, their interactions with others, and the goals they pursue.
\item \textbf{Human-Venus.} We combine multitask supervision at several levels of detail with sparse expert routing to bring all five capabilities into a single model. \mbox{Human-Venus} ranks first on Individua, leads on seven of eight public human-centric benchmarks, and surpasses its base model on all three general video benchmarks.
\item \textbf{Individua.} We introduce a multimodal benchmark with 5,000 questions across 18 subtasks. Its questions test whether models can follow a person across observations, distinguish the roles of participants in a shared event, and infer each person's intentions from their actions.
\end{itemize}

\FloatBarrier

\headingroom
\section{Related Work}
\label{sec:related}

\headingroom
\subsection{General Vision-Language Models}

Early vision-language models use contrastive training to associate images with text in a shared embedding space~\cite{clip}. Learnable visual queries and visual instruction tuning enable language models to answer open-ended questions about an image~\cite{blip2,llava}. Extending this ability to video brings a trade-off between spatial detail and temporal coverage. A small movement of the fingers may be visible only at high resolution, while its significance may become apparent several seconds later. The Qwen-VL, InternVL, and MiniCPM-V families explore different ways to retain visual detail within a limited sequence of tokens, including dynamic resolution and visual token compression~\cite{qwen25vl,qwen3vl,qwen35,qwen3827,internvl3,internvl35,minicpmv}.

Video-LLaVA, LLaVA-NeXT-Video, and the OneVision models combine image and video supervision~\cite{videollava,llavanextvideo,onevision,onevision2}, while InternVideo3 learns representations over longer sequences~\cite{internvideo3}. Temporal localization, referring video description, and segmentation help models locate an event in time and space~\cite{timechat,videorefer,sa2va}. In human understanding, the meaning of a gesture can depend on a brief change in expression or on a response that follows much later. Such cues often contribute little to a general description of the scene, motivating human-centric models and benchmarks that connect fine-grained perception with reasoning about behavior in context.\par

\headingroom
\subsection{Human-Centric Vision-Language Models}

Person re-identification aims to distinguish individuals despite changes in appearance, pose, and viewpoint~\cite{reid,reidsurvey,mevid}. VideoForest and \mbox{ISYV-Model} extend this line of inquiry to videos in which a person may disappear and return in a different scene. Trajectories and reference portraits help locate the observations relevant to a query about that individual~\cite{videoforest,isyv}. Once a model locates the person, it needs finer visual detail to interpret their behavior. HumanVLM examines fine-grained cues in faces, bodies, and their surroundings~\cite{humanvlm}. Work on motion understanding extends action recognition~\cite{i3d} to distinctions such as direction, repetition, and the progression of a movement~\cite{motionsight}.

Social context plays a central role in interpreting these movements. Emotion-LLaMA integrates multiple cues to recognize affect~\cite{emotionllama}, while HumanOmni combines facial and bodily cues across modalities and HumanOmniV2 draws on the wider scene to infer intentions~\cite{humanomni,humanomniv2}. Despite this progress, a model that describes an interaction in detail can still confuse the person who initiates it with the one who responds. Methods that follow a designated person, in turn, often rely on a fixed reference and support a narrower range of questions about behavior. We develop \mbox{Human-Venus} to bring these capabilities together in a single model that follows each participant across observations and uses their behavior to infer their role and intentions.

\headingroom
\subsection{Human-Centric Benchmarks}

\begingroup\widowpenalties 5 10000 10000 10000 10000 0\relax
Human-MME evaluates human attributes and interactions in images~\cite{humanmme}. HumanVBench and HumanVideo-MME broaden the evaluation to activities and relationships that develop over time~\cite{humanvbench,humanvideomme}. MotionBench and FAVOR examine how well models resolve subtle movements and local action details~\cite{motionbench,favor}. HAICBench adds distinctions involving action order, repetition, and interactions among participants~\cite{haic}. NExT-QA covers event order and causality~\cite{nextqa}, while IntentBench and HumanSense examine social intentions and responses~\cite{humanomniv2,humansense}.

\endgroup

KnowMeBenchV2 follows recurring individuals across episodes~\cite{knowmebenchv2}, while controlled changes to character names and visual inputs reveal that models can recognize an action yet attribute it to the wrong person~\cite{charactertrack}. When identity matching and behavior understanding are evaluated on separate examples, it remains unclear whether a model can follow a particular person through an interaction. We introduce Individua to address this gap by asking how each participant's actions unfold, what role they play in the exchange, and what they intend to achieve.

\FloatBarrier

\headingroom
\section{Architecture and Training of Human-Venus}
\label{sec:model}
\begingroup
\captionsetup{skip=10pt}
\setlength{\intextsep}{20pt}

\mbox{Human-Venus} builds on \mbox{Qwen3.5-27B}~\cite{qwen35} to integrate information about individuals across images and videos. The training tasks range from identifying a momentary change in posture to inferring a person's intentions over several exchanges. The visual encoder and connector supply visual tokens to the language model, which processes them together with the question. Figure~\ref{fig:model_learning_framework} shows how the five dimensions of Identity-Aware Human Understanding inform the training tasks. The tasks share a common set of parameters. After warm-up, each routed layer uses the visual and linguistic context of a token to select the experts that contribute to its representation.

\begin{figure}[!htbp]
\centering
\includegraphics[width=\linewidth]{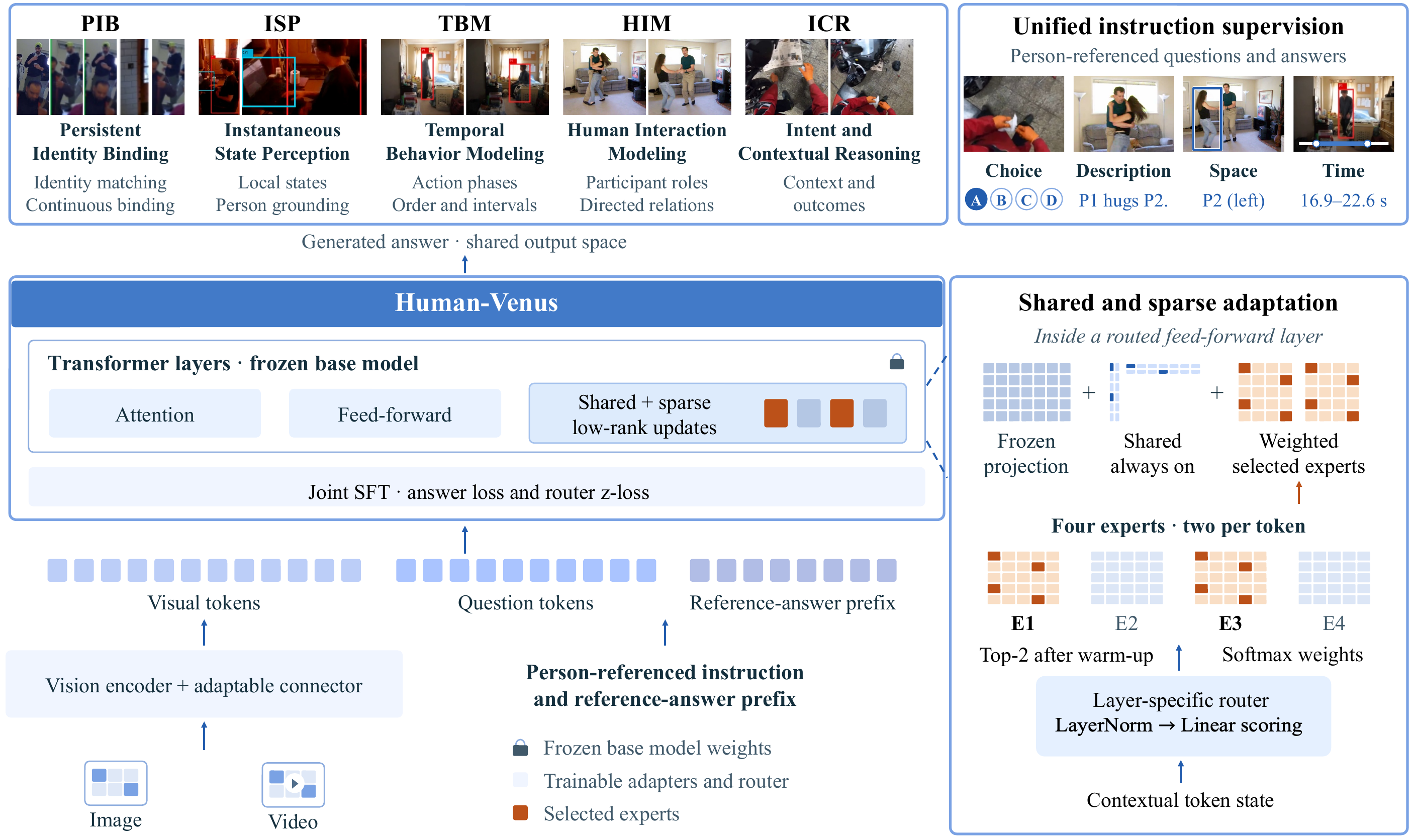}
\caption{Human-Venus architecture and training. Questions across all five dimensions share a visual encoder, connector, and language model. Shared low-rank updates adapt the connector and language projections. After warm-up, a router in each of the last 54 feed-forward layers selects two of four experts per token. The inset illustrates one such selection.}
\label{fig:model_learning_framework}
\end{figure}
\endgroup

\headingroom
\subsection{Identity-Aware Human Understanding}
\label{sec:cap}
\begingroup

People who take part in the same event often experience it differently. A gesture can mark the end of one person's action and the beginning of another's response. To understand the exchange from either participant's perspective, a model needs to follow that person across observations while accounting for how other people and objects shape the course of the activity.

At any moment, appearance and posture give us a direct view of a person's state. Following successive states over time reveals how an action unfolds. In a shared activity, a participant's role also depends on how they handle objects and how their actions relate to those of others. Events before and after an action help explain what makes it possible, what the person seeks to achieve, and what changes as a result. The five dimensions of Identity-Aware Human Understanding capture these connections. Table~\ref{tab:framework} illustrates them through a single exchange.

\begin{table}[!htbp]
\caption{Five dimensions of Identity-Aware Human Understanding. The examples follow one object exchange and illustrate how the evidence changes with the question.}
\label{tab:framework}
\ReportTableSetup{4pt}{1.25}
\begin{tabularx}{\linewidth}{@{}lP{.28\linewidth}Y Y@{}}
\toprule
Code & Dimension & Example question & Evidence to preserve \\
\midrule
PIB & Persistent Identity Binding & Who picks up the cup in the earlier view? & Correspondence across changes in view, position, and visibility. \\
ISP & Instantaneous State Perception & Is the hand touching the cup? & Contact between the specified hand and object at one moment. \\
TBM & Temporal Behavior Modeling & When does the person lift the cup? & The transition from resting on the table to moving with the hand. \\
HIM & Human Interaction Modeling & Who receives the cup from this person? & The direction of transfer and each~participant’s~role. \\
ICR & Intent and Contextual Reasoning & What indicates that the person offers the cup to someone? & The reach toward the recipient and the recipient's subsequent grasp. \\
\bottomrule
\end{tabularx}
\end{table}

\textbf{Persistent Identity Binding~(PIB).} Changes in viewpoint and posture can make two observations of the same person look quite different. When several people look alike, distinctive local features and continuity of movement help distinguish them. These cues let us follow each participant through a scene and recognize them when they return after an absence or a change in viewpoint.

\textbf{Instantaneous State Perception~(ISP).} A person's appearance, posture, small movements, and focus of attention describe their state at a particular moment. Spatial relations to nearby people and objects help situate the person in the scene. Important details may occupy a small region of the image or depend on the precise alignment of body parts. Resolving these details gives the model a fine-grained account of the person's current state against which to interpret later changes.

\textbf{Temporal Behavior Modeling~(TBM).} The order and duration of successive states give an action its temporal structure. Two movements that look alike in isolated frames may differ in direction or in how they begin and end. Understanding a person's behavior requires following these changes at several timescales, from the boundaries of a single movement to transitions between phases and patterns of repetition across the course of an extended activity.

\headingroom
\textbf{Human Interaction Modeling~(HIM).} Much of what people do involves other people, objects, and the surrounding environment. A participant's role depends on whom or what their actions affect and on the direction of each interaction. Roles can change as an activity unfolds. A participant may respond to an earlier action and, in turn, prompt someone else to act. Tracking these changing relations places the individual's behavior in its physical and social context.

\textbf{Intent and Contextual Reasoning~(ICR).} The meaning of an action depends on a person's prior experience, present circumstances, and the events that follow. Similar actions can serve different purposes, and people may pursue the same goal in different ways. Changes in the individual's state, the course of their actions, and their interactions with others help identify the conditions that enable an action, infer its purpose, and assess its effects on the participants and their surroundings.

\headingroom
\subsection{Human-Centric Training Data}
\label{sec:train_data}

A person's contact with an object can reveal their state at a particular moment, distinguish them from another participant, and mark a transition in an activity. Although these judgments draw on the same visual evidence, the annotations that support them often appear separately. A region annotation locates the object, a relation records who holds it, and an action label specifies what happens over an interval. Learning across the five dimensions requires knowing which of these observations describe the same person and how they relate to one another.

In our training corpus, \emph{person-specific evidence chains} link each individual to their states, actions, and interactions while preserving the image region or time interval in which each observation can be verified. As Figure~\ref{fig:training_data} illustrates, a single chain supports several forms of supervision because a fact that answers one question can also specify the person or the interval of interest in another question about the same activity.

\begin{figure}[!htbp]
\centering
\includegraphics[width=.995\linewidth]{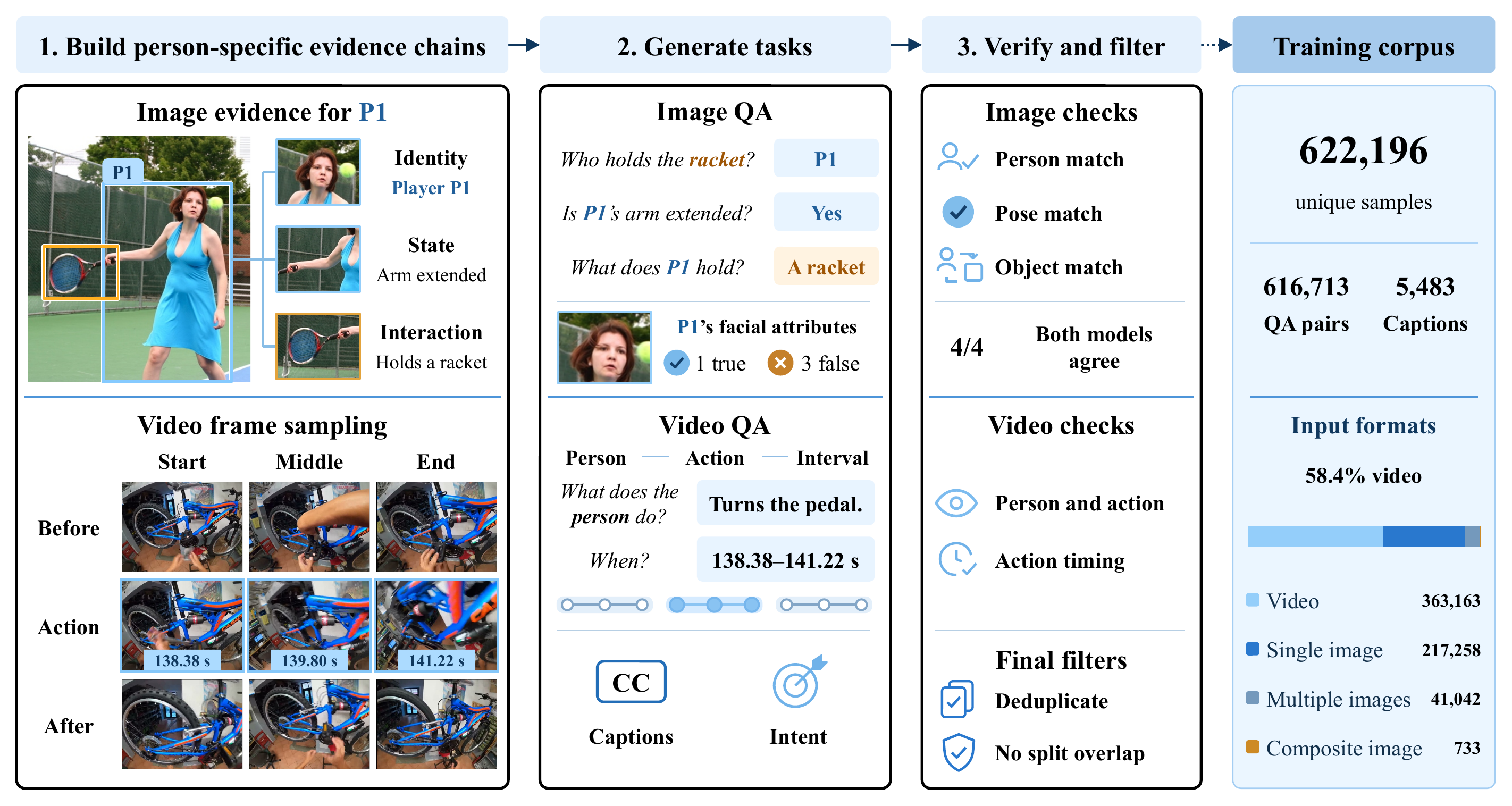}
\caption{Training data from person-specific evidence chains. Each chain connects observations of a person to their states, actions, and interactions. The same evidence supports questions about visible details and the person's likely goal. Visual checks verify the links that support each answer before the example enters the training set.}
\label{fig:training_data}
\end{figure}

Identity annotations establish which observations across different views belong to the same person. Within each scene, the region occupied by that person provides a spatial reference for associating their face and body parts with the objects they handle. Facial and body landmarks refine these associations, preserving the details needed to describe appearance, posture, attention, and physical contact at a particular moment. When several people perform similar actions, we record who initiates each interaction and who responds. Preserving this direction helps distinguish the participants even when their roles change in the course of an exchange.

In video, successive observations extend the chain over time and place each action in the context of what comes before and what follows. Where temporal boundaries are available, we sample the beginning, middle, and end of three consecutive phases centered on the target action. Across these nine frames, changes in physical contact and object state reveal how the action unfolds and what it accomplishes. Recording how other participants respond at each stage makes it possible to follow each person's role from one phase of an exchange to the next.

Reversing which part of a relation is given and which part the model must infer yields complementary training examples. Given a person, the model can be asked which object they hold, while a question that names the object can ask the model to locate its holder. That same relation can identify the person whose appearance or body position the model must describe. In video, the same principle links action recognition and temporal localization. One question specifies the interval and asks what the person does, while its counterpart describes the action and asks the model to locate it in time for that same individual.

Combining several links in a chain produces questions about a person who satisfies more than one condition. In a group scene, each attribute, action, or relation mentioned in the question may be visible somewhere in the image, yet no individual may satisfy all the conditions. A correct answer therefore depends on checking the full set of conditions against each participant, including the possibility that none of them qualifies. For longer activities, combining changes in state before and after an action with the outcome of an interaction supports extended descriptions as well as questions about the conditions that enable the action and the participant's likely goal.

Before a training example enters the corpus, we check the visual evidence that connects the proposed answer to the person in question. For facial attributes, \mbox{GPT-5.6-Sol}~\cite{gpt56sol} examines the full image and a face crop to produce one statement supported by the image and three alternatives that contradict visible details. \mbox{Gemini-3.7-Flash}~\cite{gemini37} independently reviews all four statements, and an example qualifies only if both models agree on every judgment. For action sequences, \mbox{Gemini-3.7-Flash} checks the timing against the phase annotations, while \mbox{GPT-5.6-Sol} verifies that the action and its participants are visible. These checks exclude ambiguous timing, inconsistent references to people, and answers with insufficient visual support.

Filtering and deduplication leave 622,196 distinct training examples, of which 616,713 are question--answer pairs and 5,483 are captions. Video accounts for 363,163 examples, or 58.4\% of the corpus, with images contributing the remaining 259,033. Across both formats, questions derived from the same evidence chain preserve the connection between a person and their actions even as the task changes. Identifying a participant determines which actions the model must describe, while a description of those actions can in turn distinguish that person from others in the scene.

\headingroom
\endgroup
\subsection{Supervised Fine-Tuning}
\label{sec:sft}
\begingroup

Multitask supervised fine-tuning brings the five dimensions of human understanding together in a single model. To explain a person's role in an interaction, the model may need to identify that individual from a local detail and then trace how the participants respond to one another. Shared low-rank adapters learn representations of people across tasks, while sparse routing lets the model combine different experts as the relevant evidence changes.

Image and video tasks share a textual output format for choices, regions, time intervals, and descriptions. Let $x=(V,q)$ denote the visual observations $V$ and instruction $q$, and let $y^*$ be the reference answer. To give a short judgment and an extended description equal weight per example, we average the prediction loss over the tokens in each answer.
\begin{equation}
\label{eq:sft}
\ell_{\mathrm{SFT}}(x,y^*)=-\frac{1}{|y^*|}\sum_{t=1}^{|y^*|}\log p_{\theta}\left(y_t^*\mid x,y_{<t}^*\right).
\end{equation}

With the pretrained visual encoder and language model frozen, this objective trains shared low-rank adapters~\cite{lora} in the visual connector and the attention and feed-forward projections of the language model. Drawing on sparse routing~\cite{sparsemoe,switch}, shared experts~\cite{deepseekmoe}, and low-rank expert adaptation~\cite{mixlora}, we equip each of the last 54 of the 64 language model layers with four experts. For the gate, up, and down projections $p$ in layer $l$, the contribution of expert $e$ augments the shared update.
\begin{equation}
\label{eq:routed_projection}
W_{l,p}^{(e)}=W_{l,p}^{0}+\Delta W_{l,p}^{\mathrm{shared}}+\Delta W_{l,p}^{(e)}.
\end{equation}
The pretrained weights $W_{l,p}^{0}$ remain fixed. The shared update $\Delta W_{l,p}^{\mathrm{shared}}$ has rank 64 and applies to every token. Each selected expert adds its own rank-8 update $\Delta W_{l,p}^{(e)}$. All three projections use the same expert index. The expert outputs $F_l^{(e)}$ are combined after the gated nonlinearity.

At position $t$, the input $h_{l,t}$ to the feed-forward network reflects the visual observations, the question, and the preceding answer tokens. Each routed layer has its own linear router $R_l$, which scores the four experts and selects the two with the highest scores.
\begin{equation}
\label{eq:expert_scores}
s_{l,t}=R_l\,\operatorname{LayerNorm}(h_{l,t}).
\end{equation}
\begin{equation}
\label{eq:expert_selection}
\mathcal{S}_{l,t}=\operatorname{TopK}\bigl(s_{l,t},2\bigr).
\end{equation}
A softmax over the selected pair $\mathcal{S}_{l,t}$ yields two mixture weights. These weights determine each expert’s contribution to the output at that position.
\begin{equation}
\label{eq:expert_weights}
g_{l,t,e}=\frac{\exp s_{l,t,e}}{\sum_{j\in\mathcal{S}_{l,t}}\exp s_{l,t,j}},\qquad e\in\mathcal{S}_{l,t}.
\end{equation}
\begin{equation}
\label{eq:expert_output}
o_{l,t}=\sum_{e\in\mathcal{S}_{l,t}}g_{l,t,e}\,F_l^{(e)}(h_{l,t}).
\end{equation}

The router learns through the mixture weights in Equation~\eqref{eq:expert_weights}. Its choice of experts can vary across questions about the same scene and within a single answer as attention shifts from the person who initiates an action to the person who responds.

An early preference for a few experts can limit the training signal available to the others~\cite{lossfree}. During warm-up, we weight all four experts equally so that each learns from the full task mixture. The selection rule in Equation~\eqref{eq:expert_selection} applies for the rest of training and at inference.

During joint training of the adapters and routers, a router $z$-loss~\cite{stmoe} controls the scale of the logits. Let $\mathcal{I}$ denote the routed layer and token positions in an example. The full training objective combines the two terms with $\lambda_z=10^{-3}$.
\begin{equation}
\label{eq:training}
\ell=\ell_{\mathrm{SFT}}+
\frac{\lambda_z}{|\mathcal{I}|}\sum_{(l,t)\in\mathcal{I}}
\left(\log\sum_{e=1}^{4}\exp s_{l,t,e}\right)^2.
\end{equation}
The answer loss trains the selected experts in proportion to their contributions, while the regularizer controls the scale of all four scores. Across the five dimensions, examples about the same person contribute to a shared representation even when they call for different judgments. Within a response, the router can draw on different combinations of experts as the model moves from identifying a participant to explaining that person's role in the exchange.
\par\endgroup

\FloatBarrier

\headingroom
\section{Design and Construction of the Individua Benchmark}
\label{sec:benchmark}
\begingroup
\setlength{\intextsep}{16pt}

\textbf{Individua} evaluates how well a model follows individuals across observations, distinguishes their roles in a shared activity, and infers their intentions from what they do and how others respond. Two participants may act in the same sequence of events yet pursue different goals. The choice of participant therefore determines which observations support the answer to a question about intent. Individua contains 5,000 questions across 18 subtasks, with 1,000 questions devoted to each of the five dimensions of Identity-Aware Human Understanding.

\headingroom
\subsection{Data Sources and Annotations}

Individua draws on five datasets with complementary annotations of people and their activities. Action intervals from Charades~\cite{charades} and relations between people and objects from Action Genome~\cite{actiongenome} together support 1,983 questions. VidOR~\cite{vidor} supplies trajectories and directed relations for 1,272 questions, while Ego4D~\cite{ego4d} contributes 745 questions from a participant's own viewpoint. Identity labels from MEVID~\cite{mevid} support 1,000 questions across camera views. Together, these annotations link 5,000 questions to 3,811 distinct images and video clips.

\begin{figure}[!htbp]
\centering
\includegraphics[width=\linewidth]{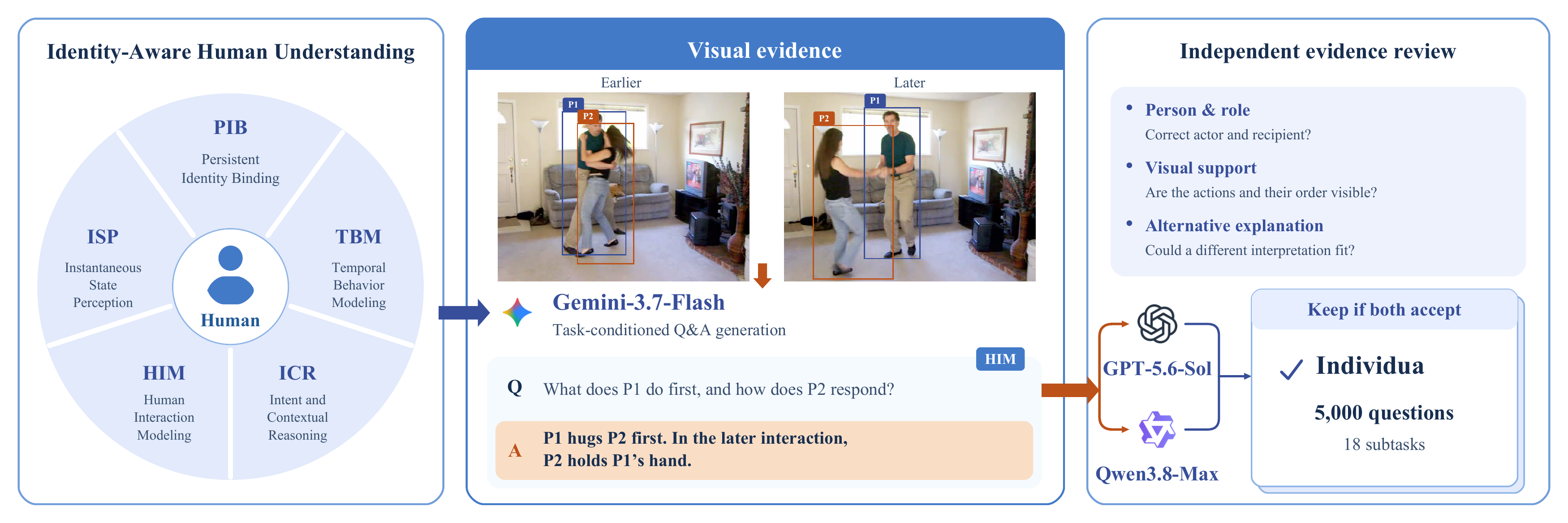}
\caption{Construction of an interaction question in Individua. The earlier and later observations establish how the two participants exchange roles. The question and reference answer capture the order and direction of both gestures. Independent reviewers check the visual evidence and consider alternative interpretations.}
\label{fig:individua_construction}
\end{figure}

A question about a person's posture or the object they hold can often be answered from a single frame. To establish when contact begins or ends, the selected frames must show the person's hand and the object both before and after the transition. In an interaction, the order of actions and responses reveals how the participants' roles change over time.

Figure~\ref{fig:individua_construction} illustrates how the direction of an interaction can change while both participants remain in view. P1 initiates a hug in the earlier observation, whereas P2 takes P1's hand in the later one. Consistent participant labels across the two observations allow each gesture to be attributed to the person who initiates it. A question about the exchange as a whole can then test whether a model recognizes how the two participants' roles change over time.

The same principle guides the selection of evidence for questions about intent. An action considered in isolation can be consistent with several goals. The preceding events establish which courses of action are available to the person, and what happens next can help distinguish the goal they pursue. Keeping these observations with the target action yields a record of the person's activity at several time scales. Depending on which part of the record a question concerns, the same clip can show what a person does, when they do it, and which goal best explains their actions.

\headingroom
\subsection{Task Design and Dataset Statistics}

The 18 subtasks in Table~\ref{tab:subtasks} draw on these different time scales. Holding the visual input fixed while varying the question reveals which aspects of an activity the model can interpret. For example, the same sequence can show whether a person touches an object, when the contact begins and ends, and how the object moves afterward. Each judgment calls for a different part of the sequence. In all, 230 visual inputs support questions in two or more dimensions. Together, these inputs account for 1,118 of the 5,000 questions in the full benchmark.

\begin{table}[!htbp]
\caption{Annotation priorities and question counts for the 18 Individua subtasks. Each dimension contains 1,000 questions. A dash indicates that a format is unused in that subtask.}
\label{tab:subtasks}
\ReportTableSetup{3pt}{1.23}
\begin{tabularx}{\linewidth}{@{}lP{.24\linewidth}Yrrrr@{}}
\toprule
ID & Subtask & Annotation focus & Choice & Description & Interval & Total \\
\midrule
PIB-1 & Matching across observations & Reference person and visible candidates & 500 & -- & -- & 500 \\
PIB-2 & Pairwise identity judgments & Whether the pair depicts one person & 400 & -- & -- & 400 \\
PIB-3 & Identity continuity over time & Mismatch along an ordered path & 100 & -- & -- & 100 \\
\addlinespace[3pt]
ISP-1 & Holding and contact & Contact of the marked person and object & 200 & 100 & -- & 300 \\
ISP-2 & Posture and local state & Local pose or body configuration & 200 & 50 & -- & 250 \\
ISP-3 & Attention and spatial relations & Direction of gaze or spatial position & 150 & 100 & -- & 250 \\
ISP-4 & Appearance and scene context & Visible attributes of the given person & 150 & 50 & -- & 200 \\
\addlinespace[3pt]
TBM-1 & Actions within an interval & Action tied to a specified time span & 250 & 50 & -- & 300 \\
TBM-2 & Order of actions & Relative order of two or more actions & 150 & 100 & -- & 250 \\
TBM-3 & Temporal localization & Start and end of the target action & -- & -- & 300 & 300 \\
TBM-4 & Repetition and state changes & Repeated act or change between states & 150 & -- & -- & 150 \\
\addlinespace[3pt]
HIM-1 & Directed person–object relations & Subject, relation, and object instance & 200 & 100 & -- & 300 \\
HIM-2 & Changes in person–object relations & Change in contact, attention, or position & 150 & 50 & -- & 200 \\
HIM-3 & Direction of interpersonal actions & Initiator and recipient of the action & 200 & 100 & -- & 300 \\
HIM-4 & Participant roles and responses & Who responds to whom and in what order & 150 & 50 & -- & 200 \\
\addlinespace[3pt]
ICR-1 & Immediate goals & Purpose supported by later behavior & 320 & 80 & -- & 400 \\
ICR-2 & Enabling conditions and action dependencies & Earlier state or action enabling the next step & 280 & 70 & -- & 350 \\
ICR-3 & Outcomes and counterfactuals & Observed outcome or one altered condition & 200 & 50 & -- & 250 \\
\midrule
\textbf{All} & \textbf{Individua} & & \textbf{3,750} & \textbf{950} & \textbf{300} & \textbf{5,000} \\
\bottomrule
\end{tabularx}
\end{table}

The choice of answer format depends on the precision and detail each judgment requires. Multiple choice suits questions for which the evidence distinguishes among a small set of alternatives. For an interaction, the alternatives can preserve the participants and actions while exchanging the roles. For an activity with several steps, they can differ in the order of events. Keeping the people and setting fixed in this way makes the answer depend on which participant acts, who responds, or when each action takes place in the sequence.

When several facts together describe an exchange, a focused description lets the model state what each participant does and how the other responds. Temporal localization calls for the start and end of an action in seconds. The resulting benchmark contains 3,750 multiple-choice questions, 950 focused descriptions, and 300 temporal localization questions. Figure~\ref{fig:individua_examples} illustrates the three formats across the five dimensions of Individua.

\begin{figure}[!htbp]
\centering
\includegraphics[width=\linewidth]{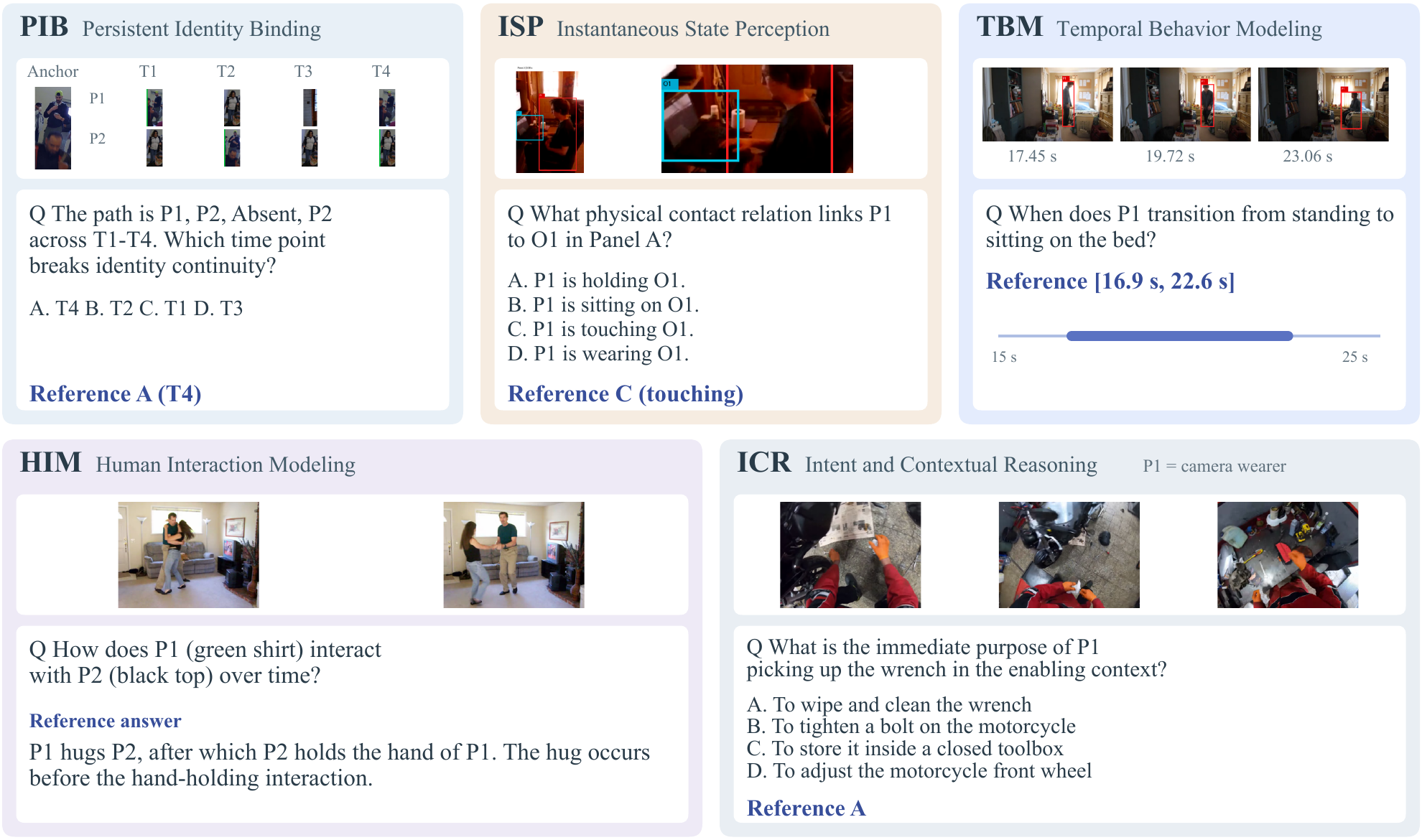}
\caption{Examples from Individua for each of the five dimensions. The panels show selected visual evidence, abbreviated questions, full multiple-choice options where applicable, and reference answers. Person labels are local to each item. The temporal band depicts the annotated interval.}
\label{fig:individua_examples}
\end{figure}

\headingroom
\subsection{Question Generation and Review}\label{sec:review}

\textbf{Question generation.} \mbox{Gemini-3.7-Flash}~\cite{gemini37} generates questions from the selected observations, the corresponding annotations, and a subtask definition. For state perception, the question targets a visible detail at a specified moment. For behavior and interaction, the generator uses the annotated sequence to ask about the course of an action or the response it elicits. For contextual reasoning, it draws on the events surrounding an action to ask about its purpose, prerequisites, or consequences. For MEVID, fixed templates turn identity labels into matching questions.

\textbf{Reference answers.} Multiple-choice options belong to the same semantic category and differ in a detail that the visual evidence can resolve. Each focused description pairs a concise answer with the individual facts it must convey. For temporal localization, the visual content and action label supply the description of the target action, while the source annotation provides its boundaries. Table~\ref{tab:formats} illustrates how the required information differs across the three answer formats.

\begin{table}[!htbp]
\caption{Reference answers for the three formats in Individua. Examples correspond to Figure~\ref{fig:individua_examples}.}
\label{tab:formats}
\ReportTableSetup{4pt}{1.58}
\begin{tabularx}{\linewidth}{@{}P{.21\linewidth}P{.34\linewidth}Y@{}}
\toprule
Format & Example reference & Evaluation criterion \\
\midrule
Multiple choice & C. P1 is touching O1 in Panel~A. & The selected option specifies the annotated relation between P1 and O1. \\
\addlinespace[5pt]
Focused description & P1 hugs P2. P2 then holds~P1's~hand. & The reference facts specify who initiates each action, who receives it, and which action occurs first. \\
\addlinespace[5pt]
Temporal localization & P1 sits down on the bed from 16.9~to~22.6~seconds. & The score measures overlap between the predicted and annotated action intervals. \\
\bottomrule
\end{tabularx}
\end{table}

\textbf{Independent review.} \mbox{GPT-5.6-Sol}~\cite{gpt56sol} and \mbox{Qwen3.8-Max}~\cite{qwen38} independently review each generated question and reference answer. For each question they examine the same observations as the model under evaluation. They check whether a detail is visible at the stated moment, whether the events occur in the specified order, and whether the description preserves each participant's role. For questions about intentions and consequences, they weigh the proposed explanation against the surrounding events. The MEVID items use a blind check. A GPT-5.6 reviewer, \mbox{Gemini-3.7-Flash}, and \mbox{Qwen3.8-Max} independently answer from the images and randomized options without access to the source labels.

\textbf{Question selection.} Both reviewers must agree that the observations support the reference answer and rule out alternative interpretations before a generated question enters Individua. This distinction matters for reasoning about goals, since several explanations may fit a single action even when the action itself is clear. For the label-based questions, all three reviewers must independently recover the annotated answer with at least 90\% confidence and rule out the other options.

\headingroom
\subsection{Evaluation Metrics}
\label{sec:scoring}
\endgroup
\begingroup
\setlength{\abovedisplayskip}{9pt}
\setlength{\abovedisplayshortskip}{6pt}
\setlength{\belowdisplayskip}{9pt}
\setlength{\belowdisplayshortskip}{6pt}

Each answer receives a score $s_i$ between 0 and 1 according to its format in Table~\ref{tab:formats}. For multiple choice, a correct answer scores 1 and an incorrect answer scores 0. Temporal localization uses temporal intersection over union, the duration shared by the predicted and reference intervals divided by the duration of their union. Missing answers score 0.

For focused descriptions, $P$ and $G$ denote the predicted and reference sets of facts. After normalization of case, punctuation, and spacing, each distinct fact counts once. The F1 score balances precision and recall using exact matches between the two sets.
\[
\mathrm{F}_1(P,G)=\frac{2|P\cap G|}{|P|+|G|}.
\]
For each subtask $t$, the mean score covers all its questions $\mathcal{Q}_t$. The dimension score $D_d$ averages these means across the subtasks $\mathcal{T}_d$ in dimension $d$ on a scale from 0 to 100.
\begin{equation}
D_d=\frac{100}{|\mathcal{T}_d|}\sum_{t\in\mathcal{T}_d}
\left(\frac{1}{|\mathcal{Q}_t|}\sum_{i\in\mathcal{Q}_t}s_i\right).
\label{eq:individua_dimension}
\end{equation}
Each subtask contributes equally to its dimension score. The overall Individua score $S$ is the arithmetic mean of the five dimension scores.
\begin{equation}
S=\frac{1}{5}\sum_{d=1}^{5}D_d.
\label{eq:individua}
\end{equation}
Each dimension thus contributes one fifth of the total. The five scores alongside the mean show how models with similar overall performance differ in their understanding of individuals.

\endgroup

\FloatBarrier

\headingroom
\section{Experiments}
\label{sec:eval}
\begingroup
\setlength{\intextsep}{20pt}

We use 14 open-source baselines across the benchmarks, including \mbox{Qwen3.5-27B}~\cite{qwen35}, and three closed-source models, \mbox{GPT-5.6-Sol}~\cite{gpt56sol}, \mbox{Gemini-3.7-Flash}~\cite{gemini37}, and \mbox{Qwen3.8-Max}~\cite{qwen38}. We remove audio tracks from all videos before inference and exclude subtasks that require audio, restricting the comparison to tasks that can be answered from visual evidence alone. For most video benchmarks, \mbox{Human-Venus} processes up to 32 frames per clip, sampled at 2 fps on HumanVBench, FAVOR, and HAICBench. MotionChat processes the sampled FAVOR frames as separate images through its native multi-image interface. On MVBench, MotionBench, and Video-Holmes, we sample frames uniformly over the full duration of each video, using 32, 48, and 64 frames, respectively.

\headingroom
\subsection{Results on Individua}
\label{sec:individua_evaluation}

\mbox{Human-Venus} ranks first overall on Individua, with the highest scores in TBM, HIM, and ICR (Table~\ref{tab:individua}). All three require the model to connect observations of a person at different stages of an activity. Recognizing a movement is often enough to describe the person's activity at a given moment, whereas understanding their role in an exchange requires following how others respond and what the person does next.

\begin{table}[!htbp]
\caption{Individua results on 5,000 questions. The overall score is the mean of the five dimensions defined in Table~\ref{tab:framework}.}
\label{tab:individua}
\ReportTableSetup{6pt}{1.27}
\begin{tabularx}{\linewidth}{@{}Xrrrrrr@{}}
\toprule
Model & PIB & ISP & TBM & HIM & ICR & Macro avg. \\
\midrule
\multicolumn{7}{@{}l}{\textit{Open-source models}} \\
Qwen2.5-VL-32B-Instruct~\cite{qwen25vl} & 75.67 & 57.68 & 42.58 & 50.12 & 58.94 & 57.00 \\
Qwen3-VL-32B-Instruct~\cite{qwen3vl} & 73.12 & 62.52 & 43.27 & 53.77 & 65.15 & 59.57 \\
LLaVA-NeXT-Video-34B~\cite{llavanextvideo} & 28.93 & 53.97 & 28.86 & 49.12 & 51.66 & 42.51 \\
\mbox{InternVL3-38B-Instruct}~\cite{internvl3} & 54.53 & 61.08 & 36.24 & 55.39 & 63.21 & 54.09 \\
InternVL3.5-38B-Instruct~\cite{internvl35} & 53.80 & 63.63 & 39.12 & 54.12 & 61.99 & 54.53 \\
MotionChat~\cite{motionsight} & 56.38 & 55.71 & 32.42 & 50.21 & 54.14 & 49.77 \\
MiniCPM-V 2.6~\cite{minicpmv} & 32.40 & 55.70 & 32.71 & 47.54 & 53.77 & 44.43 \\
HumanOmni-7B-Video~\cite{humanomni} & 29.67 & 56.72 & 24.52 & 48.88 & 45.07 & 40.97 \\
Qwen3.8-27B~\cite{qwen3827} & 76.13 & 56.39 & 28.05 & 44.15 & 51.32 & 51.21 \\
InternVideo3-8B-Instruct~\cite{internvideo3} & 51.65 & 57.62 & 35.61 & 49.38 & 61.82 & 51.22 \\
LLaVA-OneVision-2-8B-Instruct~\cite{onevision2} & 41.47 & 59.78 & 36.96 & 49.88 & 62.44 & 50.11 \\
Video-LLaVA-7B~\cite{videollava} & 29.33 & 42.32 & 15.58 & 12.38 & 15.78 & 23.08 \\
Qwen3.5-9B~\cite{qwen35} & 70.28 & 62.87 & 44.73 & 56.78 & 62.88 & 59.51 \\
\midrule
\mbox{Qwen3.5-27B}~\cite{qwen35} & 72.83 & \textbf{66.75} & 51.16 & 57.80 & 67.13 & 63.13 \\
\midrule
\multicolumn{7}{@{}l}{\textit{Closed-source models}} \\
\mbox{GPT-5.6-Sol}~\cite{gpt56sol} & \textbf{94.50} & 63.02 & 35.17 & 53.75 & 61.33 & 61.56 \\
\mbox{Gemini-3.7-Flash}~\cite{gemini37} & 80.50 & 66.04 & 38.74 & 54.28 & 63.69 & 60.65 \\
\mbox{Qwen3.8-Max}~\cite{qwen38} & 84.13 & 65.32 & 47.33 & 58.31 & 69.90 & 65.00 \\
\midrule
\multicolumn{7}{@{}l}{\textit{Our model}} \\
\rowcolor{TitleTint}\mbox{Human-Venus} & 78.70 & 65.62 & \textbf{54.61} & \textbf{61.35} & \textbf{72.26} & \textbf{66.51} \\
\bottomrule
\end{tabularx}
\end{table}

\mbox{Qwen3.8-Max}, the strongest closed-source model on Individua, performs similarly to \mbox{Human-Venus} on ISP. The difference widens to 7.28 points in favor of \mbox{Human-Venus} on TBM, largely because it more accurately distinguishes the order of actions and recognizes repetitions or changes of state. Our training data pair questions about what a person does during an interval with questions about when that person performs a specified action. When a movement recurs, locating a particular occurrence requires attending to the state that precedes it and the change that follows, the same cues that distinguish successive stages of an activity.

Following these changes also helps establish how participants influence one another. When an object changes hands, the sequence of contacts identifies who passes it to whom, while the recipient's response can help explain why the first person offers it. The largest gains over the base model in HIM concern precisely these changes in a person's relation to an object and the responses of other participants. The advantage extends to ICR, where \mbox{Human-Venus} surpasses all three closed-source models in reasoning about goals, enabling conditions, and outcomes.

In a person-specific evidence chain, the detail that answers a perceptual question can also help explain an intention. Training on both kinds of questions updates the same low-rank adapters, allowing the model to learn a common representation of the exchange. As the question shifts from describing a gesture to explaining its purpose, the router can select a different pair of experts for each token based on the visual evidence and the preceding text.

Subtask weighting helps explain the gap to closed-source models on PIB, where \mbox{Human-Venus} leads all open-source baselines. Across the full set of PIB questions, \mbox{Human-Venus} gives more correct answers than \mbox{Gemini-3.7-Flash}. The ranking reverses when the three subtasks receive equal weight because \mbox{Gemini-3.7-Flash} performs better at detecting a single mismatch across four observations. These items constitute a tenth of the questions but carry a third of the score. They also account for about three quarters of the gap to \mbox{GPT-5.6-Sol}. The blind review in Section~\ref{sec:review} may also favor \mbox{Gemini-3.7-Flash} and \mbox{Qwen3.8-Max}, since a MEVID question enters the benchmark only if both models and a third reviewer independently answer it correctly with high confidence.

\headingroom
\subsection{Human-Centric Understanding}
\label{sec:external_human}

\begingroup
\emergencystretch=1em
To evaluate \mbox{Human-Venus} on public benchmarks for human understanding, we select five that emphasize fine-grained perception and three that focus on reasoning about behavior in context. \mbox{Human-Venus} ranks first on seven of the eight, ahead of all three closed-source models, and second on \mbox{NExT-QA}. It improves on the base model across all eight benchmarks, with the largest gains in the interpretation of visual details in still images and in social reasoning.\par
\endgroup

\endgroup
\headingroom
\subsubsection{Perception}

Recognizing a group activity may take only a few frames, yet a brief glance or a small hand movement can determine which participant initiates an exchange. The five perception benchmarks in Table~\ref{tab:perception} probe how well models preserve such details as the visual context expands from a single view to an extended sequence. \mbox{Human-Venus} ranks first across all five, including tasks that require following several people at once.

\begin{table}[!htbp]
\caption{Human-centric perception across image and video benchmarks.}
\label{tab:perception}
\ReportTableSetup{2.8pt}{1.27}
\begin{tabularx}{\linewidth}{@{}Xrrrrr@{}}
\toprule
Model & Human-MME & HumanVBench & MotionBench & FAVOR & HAICBench \\
\midrule
\multicolumn{6}{@{}l}{\textit{Open-source models}} \\
Qwen2.5-VL-32B-Instruct~\cite{qwen25vl} & 70.00 & 58.50 & 55.45 & 49.07 & 63.50 \\
Qwen3-VL-32B-Instruct~\cite{qwen3vl} & 71.02 & 64.38 & 60.58 & 54.08 & 68.20 \\
LLaVA-NeXT-Video-34B~\cite{llavanextvideo} & 40.68 & 38.53 & 47.69 & 36.91 & 59.85 \\
\mbox{InternVL3-38B-Instruct}~\cite{internvl3} & 65.86 & 61.21 & 61.67 & 57.17 & 71.95 \\
InternVL3.5-38B-Instruct~\cite{internvl35} & 65.36 & 59.07 & 60.90 & 55.25 & 70.85 \\
MotionChat~\cite{motionsight} & 35.49 & 44.20 & 48.63 & 46.33 & 63.20 \\
MiniCPM-V 2.6~\cite{minicpmv} & 51.09 & 45.87 & 50.95 & 43.63 & 62.50 \\
HumanOmni-7B-Video~\cite{humanomni} & 23.51 & 36.61 & 39.50 & 31.62 & 46.80 \\
Qwen3.8-27B~\cite{qwen3827} & 70.73 & 55.28 & 61.42 & 49.78 & 65.35 \\
InternVideo3-8B-Instruct~\cite{internvideo3} & 55.78 & 53.20 & 58.71 & 49.77 & 69.90 \\
LLaVA-OneVision-2-8B-Instruct~\cite{onevision2} & 57.79 & 63.29 & 59.31 & 52.81 & 66.50 \\
Video-LLaVA-7B~\cite{videollava} & 31.68 & 22.31 & 38.80 & 29.11 & 32.05 \\
Qwen3.5-9B~\cite{qwen35} & 67.10 & 61.36 & 61.30 & 56.16 & 69.75 \\
\midrule
\mbox{Qwen3.5-27B}~\cite{qwen35} & 70.30 & 63.60 & 65.08 & 60.75 & 73.45 \\
\midrule
\multicolumn{6}{@{}l}{\textit{Closed-source models}} \\
\mbox{GPT-5.6-Sol}~\cite{gpt56sol} & 77.63 & 61.52 & 67.47 & 64.91 & 71.40 \\
\mbox{Gemini-3.7-Flash}~\cite{gemini37} & 72.45 & 66.15 & 68.44 & 52.65 & 71.00 \\
\mbox{Qwen3.8-Max}~\cite{qwen38} & 67.15 & 62.30 & 67.17 & 63.87 & 68.90 \\
\midrule
\multicolumn{6}{@{}l}{\textit{Our model}} \\
\rowcolor{TitleTint}\mbox{Human-Venus} & \textbf{78.69} & \textbf{66.51} & \textbf{69.11} & \textbf{66.20} & \textbf{73.50} \\
\bottomrule
\end{tabularx}
\end{table}

\begingroup
The largest improvement over the base model among the perception benchmarks comes on Human-MME~\cite{humanmme}, where the model must resolve spatial relationships from a still image. In a crowded scene, several people may be close enough to reach an object, so recognizing the object and its location alone gives little indication of who holds it. During training, we use the same annotation to ask which object a person holds or, given the object, which person holds it. Both questions direct attention to the point of contact that distinguishes the holder from nearby participants. This association also helps establish whose movements to follow in group activities, where attribute recognition and interaction understanding are the strongest areas for \mbox{Human-Venus} on \mbox{HAICBench~\cite{haic}}.

The value of preserving this detail across frames is particularly clear for movements that pass through nearly identical poses in opposite directions. A hand reaching for an object can look much like a hand withdrawing from it, with the distinction apparent only in the frames surrounding contact. Sampling the phases before, during, and after an action gives the model practice in resolving these brief transitions, which feature prominently in MotionBench~\cite{motionbench} and FAVOR~\cite{favor}. In longer activities of the kind evaluated by HumanVBench~\cite{humanvbench}, a transition can also mark the point at which another participant begins to respond.

\par\endgroup
\par\ifdim\dimexpr\pagegoal-\pagetotal\relax<4\baselineskip\pagebreak[4]\fi
\subsubsection{Reasoning}

The events surrounding an action can reveal both what makes it possible and what the person hopes to achieve. The three benchmarks in Table~\ref{tab:reasoning} examine how models draw on this context, from interpreting social cues in HumanSense~\cite{humansense} and IntentBench~\cite{humanomniv2} to explaining the causes and consequences of events in \mbox{NExT-QA}~\cite{nextqa}.

\begin{table}[!htbp]
\caption{Human-centric reasoning about social context, intentions, and relations between events.}
\label{tab:reasoning}
\ReportTableSetup{5pt}{1.27}
\begin{tabularx}{\linewidth}{@{}Xrrr@{}}
\toprule
Model & HumanSense & IntentBench & NExT-QA \\
\midrule
\multicolumn{4}{@{}l}{\textit{Open-source models}} \\
Qwen2.5-VL-32B-Instruct~\cite{qwen25vl} & 54.54 & 62.40 & 80.28 \\
Qwen3-VL-32B-Instruct~\cite{qwen3vl} & 55.61 & 64.11 & 84.50 \\
LLaVA-NeXT-Video-34B~\cite{llavanextvideo} & 42.27 & 49.46 & 72.00 \\
\mbox{InternVL3-38B-Instruct}~\cite{internvl3} & 59.50 & 60.39 & 86.48 \\
InternVL3.5-38B-Instruct~\cite{internvl35} & 55.48 & 59.80 & 86.05 \\
MotionChat~\cite{motionsight} & 46.64 & 51.69 & 78.34 \\
MiniCPM-V 2.6~\cite{minicpmv} & 48.47 & 55.00 & 77.59 \\
HumanOmni-7B-Video~\cite{humanomni} & 35.64 & 37.52 & 66.11 \\
Qwen3.8-27B~\cite{qwen3827} & 58.04 & 61.92 & 80.73 \\
InternVideo3-8B-Instruct~\cite{internvideo3} & 53.84 & 56.15 & 81.60 \\
LLaVA-OneVision-2-8B-Instruct~\cite{onevision2} & 55.88 & 61.25 & 82.39 \\
Video-LLaVA-7B~\cite{videollava} & 40.57 & 48.72 & 62.41 \\
Qwen3.5-9B~\cite{qwen35} & 55.91 & 58.72 & 82.23 \\
\midrule
\mbox{Qwen3.5-27B}~\cite{qwen35} & 59.83 & 64.93 & 84.48 \\
\midrule
\multicolumn{4}{@{}l}{\textit{Closed-source models}} \\
\mbox{GPT-5.6-Sol}~\cite{gpt56sol} & 66.39 & 66.49 & 85.99 \\
\mbox{Gemini-3.7-Flash}~\cite{gemini37} & 67.85 & 61.03 & 85.04 \\
\mbox{Qwen3.8-Max}~\cite{qwen38} & 61.90 & 65.23 & \textbf{89.02} \\
\midrule
\multicolumn{4}{@{}l}{\textit{Our model}} \\
\rowcolor{TitleTint}\mbox{Human-Venus} & \textbf{68.64} & \textbf{66.60} & 87.21 \\
\bottomrule
\end{tabularx}
\end{table}

The largest gain over the base model across the eight public benchmarks comes on HumanSense, where the meaning of a gesture often depends on how another participant responds. When someone extends a hand, for example, the other person's reaction can indicate whether the gesture is an offer of help or a request for it. By shifting the focus of the training questions between participants, we ask the model to interpret the same gesture both as a response to an earlier action and as evidence of the other person's intentions.

The first-place results on HumanSense and IntentBench suggest that this use of context carries over to judgments about social intent. In training, we derive questions about goals from the same sequences we use to describe participants' actions, allowing the model to check a possible explanation against what happens next. Questions about enabling conditions instead direct attention to the circumstances that make an action possible. The ability to reason about both causes and consequences also extends to \mbox{NExT-QA}, where \mbox{Human-Venus} ranks second overall.

\headingroom
\subsection{General Video Understanding}
\label{sec:general}

To examine how well human-centric fine-tuning transfers to general video understanding, we compare \mbox{Human-Venus} with its base model, \mbox{Qwen3.5-27B}, on three benchmarks. As Table~\ref{tab:general} shows, \mbox{Human-Venus} outperforms the base model on all three benchmarks, with gains on both short video clips and longer narratives that span multiple scenes.

\begin{table}[!htbp]
\caption{General video understanding across three benchmarks.}
\label{tab:general}
\ReportTableSetup{5pt}{1.27}
\begin{tabularx}{\linewidth}{@{}Xrrr@{}}
\toprule
Model & MVBench & Perception Test & Video-Holmes \\
\midrule
\multicolumn{4}{@{}l}{\textit{Open-source models}} \\
Qwen2.5-VL-32B-Instruct~\cite{qwen25vl} & 64.08 & 64.79 & 44.86 \\
Qwen3-VL-32B-Instruct~\cite{qwen3vl} & 71.98 & 76.25 & 46.92 \\
LLaVA-NeXT-Video-34B~\cite{llavanextvideo} & 50.68 & 52.06 & 30.87 \\
\mbox{InternVL3-38B-Instruct}~\cite{internvl3} & 78.58 & 79.33 & 47.14 \\
InternVL3.5-38B-Instruct~\cite{internvl35} & 77.10 & 75.60 & 45.07 \\
MotionChat~\cite{motionsight} & 65.08 & 65.66 & 37.51 \\
MiniCPM-V 2.6~\cite{minicpmv} & 55.58 & 55.31 & 36.20 \\
HumanOmni-7B-Video~\cite{humanomni} & 48.48 & 51.27 & 26.51 \\
Qwen3.8-27B~\cite{qwen3827} & 67.45 & 69.59 & 47.85 \\
InternVideo3-8B-Instruct~\cite{internvideo3} & 71.18 & 72.05 & 41.48 \\
LLaVA-OneVision-2-8B-Instruct~\cite{onevision2} & 64.80 & 65.09 & 40.56 \\
Video-LLaVA-7B~\cite{videollava} & 44.12 & 44.68 & 24.12 \\
Qwen3.5-9B~\cite{qwen35} & 68.08 & 67.45 & 47.52 \\
\midrule
\mbox{Qwen3.5-27B}~\cite{qwen35} & 71.98 & 72.28 & 51.12 \\
\midrule
\multicolumn{4}{@{}l}{\textit{Closed-source models}} \\
\mbox{GPT-5.6-Sol}~\cite{gpt56sol} & 77.10 & 79.69 & 41.48 \\
\mbox{Gemini-3.7-Flash}~\cite{gemini37} & 66.88 & 80.06 & 50.52 \\
\mbox{Qwen3.8-Max}~\cite{qwen38} & \textbf{79.50} & 81.37 & \textbf{56.23} \\
\midrule
\multicolumn{4}{@{}l}{\textit{Our model}} \\
\rowcolor{TitleTint}\mbox{Human-Venus} & 76.88 & \textbf{83.78} & 52.75 \\
\bottomrule
\end{tabularx}
\end{table}

A change in an object's state often marks the beginning or end of a human action. Locating the moment someone opens a door, for instance, requires determining when the door begins to move. That observation also establishes whether the door moves before or after another event, a judgment that no longer requires identifying the person. This overlap is particularly relevant to MVBench~\cite{mvbench} and Perception Test~\cite{perceptiontest}. On the latter, \mbox{Human-Venus} ranks first and records its largest gain over the base model.

Across longer intervals, a later event can reveal the significance of a detail that appears much earlier. The model encounters this problem in training when it must infer a person's goal from the outcome of an action. Related reasoning across scenes helps explain its performance on Video-Holmes~\cite{videoholmes}, where \mbox{Human-Venus} ranks second. With the pretrained visual encoder and language model frozen, the shared adapters learn from questions spanning these different time scales. The results suggest that learning to trace the effects of a person's actions also helps the model connect events across a longer narrative.

\headingroom
\section{Conclusion}

In this report, we present Identity-Aware Human Understanding, a framework that takes the individual as the starting point for interpreting human behavior. Existing multimodal models can describe a shared activity in detail yet struggle to explain how each participant's actions reflect their role and intentions. We address this gap with \mbox{Human-Venus}, a human-centric multimodal large language model that learns from person-specific evidence chains. During multitask fine-tuning, shared low-rank adapters learn from these connections while sparse expert routing lets the model adapt to the demands of each question. Separate tests of identity matching and action recognition can miss cases in which a model attributes an action to the wrong participant. We introduce Individua to test whether models can follow a particular person through a shared activity, distinguish their role from those of others, and infer their intentions from their actions. \mbox{Human-Venus} ranks first on Individua and seven of eight public human-centric benchmarks while outperforming its base model on all three general video benchmarks. Our next goal is to train models that specialize in interpreting human interactions when visual cues are ambiguous. We plan to enrich person-specific evidence chains with synchronized sensor data, using inertial measurements to distinguish camera motion from a participant's movements and to label subtle gestures more precisely. We also plan to extend Individua to assess cross-modal reasoning and long-term understanding of individuals. The proposed tasks examine how well models combine visual observations with sensor readings and infer how a person's role and intentions evolve across related events.

\FloatBarrier

\par\endgroup
\phantomsection
\addcontentsline{toc}{section}{References}
\hypersetup{urlcolor=blue!47!black}
\renewcommand{\bibfont}{\fontsize{9.45}{11.55}\selectfont}
\newcommand{\referenceparagraphs}{%
  \rightskip=0pt plus 9em\relax
  \parfillskip=0pt plus .29\linewidth\relax
  \interlinepenalty=10000\relax}
\setlength{\bibsep}{4.2pt}
\bibliographystyle{venus_references}
\bibliography{references}
\end{document}